\documentclass[11pt]{article}
\usepackage[margin=1in]{geometry}
\usepackage{amsmath,amssymb,booktabs,graphicx,microtype,hyperref}
\hypersetup{colorlinks=true,linkcolor=blue,citecolor=blue,urlcolor=blue}
\title{Uncertainty Is Not Always the Value of Computation:\\ A Two-Stage Evidence Allocation Benchmark}
\author{David Yang$^{1}$ \quad Lucas Tierney$^{1}$ \quad Nathan Madden$^{1}$\\[3pt]
Peng Yun$^{2}$ \quad James Wilson$^{1}$\\[6pt]
\small $^{1}$ Universit\'e de Montr\'eal, Montreal, Canada\\
\small $^{2}$ Fudan University, Shanghai, China}
\begin{document}
\maketitle
\begin{abstract}
Adaptive inference seeks to allocate additional computation to cases that benefit from it. Predictive uncertainty is an attractive prioritization signal, but uncertainty alone does not characterize the expected benefit of additional evidence. We study this distinction in a two-stage binary Gaussian decision model with an optional observation and a fixed batch acquisition budget. The conditional expected reduction in classification error has a closed form, allowing entropy ranking to be compared against random allocation, nominal value-of-information ranking, and an oracle quality-aware ranking. Across 20 independent seeds of 10,000 synthetic cases, entropy and value ranking agree when optional evidence quality is homogeneous. With heterogeneous quality and a 25\% budget, nominal value ranking reduces observed error from 13.85\% for entropy to 12.27\%. Under reversed quality, nominal ranking instead increases error to 18.04\%, versus 13.85\% for entropy and 12.21\% for the oracle. The experiment isolates a conditional information-acquisition mechanism motivated by adaptive medical reasoning. It does not evaluate language models, token consumption, diagnostic decisions, or clinical safety. The findings clarify when uncertainty is an adequate allocation signal and when estimating the quality of further computation is consequential.
\end{abstract}

\section{Introduction}
Increasing inference-time computation can improve difficult decisions but also impose cost on routine ones. AdaThink-Med \cite{rui} uses uncertainty and correctness during reinforcement fine-tuning to calibrate reasoning length in medical language models. It motivates an important conceptual distinction: a decision can be highly uncertain even when additional computation is unlikely to provide useful information. Conversely, a moderately uncertain decision may benefit substantially from an informative next step.

We examine this distinction in a small decision problem that admits an analytic value-of-information calculation. An initial noisy observation is available for every case. A second observation may be acquired for only a specified fraction of the cases; its informativeness can vary across groups. We ask when entropy ranking is equivalent to ranking by expected error reduction, whether quality-aware allocation improves decisions at equal cost, and what happens when the quality model is wrong. The study uses deliberately favorable access to a correctly specified initial posterior and final decoder to isolate the allocation decision. It is not a reproduction of the source language-model training method, and its classical decision-theoretic construction is not a claim of algorithmic novelty.

\section{Related work}
AdaThink-Med \cite{rui} estimates difficulty by combining rollout correctness and token entropy, then applies a difficulty-dependent length reward. Its empirical objectives include medical QA accuracy and output length. Our experiment instead uses a known binary posterior and the expected change in zero-one risk under one additional observation. Value-of-information reasoning evaluates evidence in terms of expected improvement in a decision, not uncertainty alone \cite{howard}. Cost-sensitive feature acquisition similarly considers the acquisition decision jointly with classification. We focus on the special case of one optional observation and a fixed batch budget. Predictive calibration is a related issue in practical neural models \cite{guo}; in the present benchmark the initial probabilities are calibrated by construction, so the intervention is a mismatch in the expected informativeness of future observations rather than posterior miscalibration. No training, chain-of-thought outputs, reinforcement learning, or medical QA dataset is used.

\subsection{Decision theory and optional information}
Shannon entropy quantifies uncertainty in a probability distribution \cite{shannon}; it does not incorporate the downstream utility function or the observation mechanism. Blackwell's comparison of experiments \cite{blackwell} formalizes the decision-theoretic ordering of information structures. Sequential analysis \cite{wald} considers decisions about further sampling over time. The cost of bounded computation itself is a central issue in rational metareasoning \cite{russell}. Our setting combines these perspectives in a restricted decision problem: one extra measurement of known or nominal quality and a fixed number of acquisitions. It does not optimize a sequential policy over multiple future branches.

Selective prediction and rejection rules trade coverage against error \cite{chow,geifman}. Acquiring a new measurement is different from rejecting a decision because all cases eventually receive a class prediction, including those not selected for acquisition. Active learning typically spends a labeling budget to improve a future predictor \cite{settles}; active feature acquisition spends a budget to improve a prediction by revealing additional input features \cite{shim}. The latter is closer to the present design. We hold the classifier fixed and isolate allocation, instead of jointly training a policy and a predictor.

\subsection{Adaptive reasoning and shared medical states}
Bayesian approximations such as dropout \cite{gal}, calibration methods \cite{guo}, and uncertainty evaluation under dataset shift \cite{ovadia} address the reliability of predictive confidence. Chain-of-thought prompting \cite{wei}, self-consistency across reasoning trajectories \cite{wang}, and compute-optimal test-time scaling \cite{snell} show different ways of using inference computation. In medical reasoning, m1 \cite{huang} investigates test-time scaling, whereas AdaThink-Med \cite{rui} targets adaptive reasoning length. Unlike these systems, our allocation scores are analytic functions, and additional computation is represented by one independent Gaussian observation rather than generated tokens. The comparison therefore cannot establish efficiency for any language model.

MedDream \cite{meddream} uses a shared radiographic latent state for clinical reasoning and report-conditioned evidence generation. A possible future question is whether the uncertainty of such a state can predict the incremental utility of another computational or information-gathering operation. The present model supplies only a conceptual distinction between uncertainty of the current decision and expected value of a future observation. It does not evaluate MedDream or treat a generated radiograph as independently acquired clinical evidence; generated content may be correlated with the current state and may not contribute additional information about the patient.

\section{Methods}
\subsection{Generative process and cost model}
Each instance has a binary class $Y\in\{-1,+1\}$ with equal prior probability, an independently sampled group $G\in\{0,1\}$ with equal probabilities, and independent standard Gaussian noise variables $\epsilon_0,\epsilon_1$. The first observation is
\begin{equation}
 X_0=bY+\epsilon_0,\qquad b=0.9.
\end{equation}
The log likelihood ratio is $L=2bX_0$ and $p=\Pr(Y=1\mid X_0)=\operatorname{sigmoid}(L)$. Initial classification is $\operatorname{sign}(L)$, with the positive class used at a tie. A second observation, not yet available to the allocator, is generated by
\begin{equation}
 X_1=a_GY+\epsilon_1,\qquad a_G>0.
\end{equation}
When acquired, the classifier uses the correctly specified likelihood contribution $L_1=2a_GX_1$ and classifies with the sign of $L+L_1$. This decoder is shared by all allocation policies, including those using misspecified acquisition scores. This separation isolates the ranking error and gives the decoder privileged knowledge of actual quality. It should not be interpreted as an implementable method when actual quality is unknown at every stage.

\begin{table}[h]
\centering\small
\caption{Evidence quality scenarios. Nominal quality is available to nominal value ranking; actual quality generates the optional observation and is used by the final decoder.}
\begin{tabular}{lcccc}\toprule
Scenario & Nominal $a_0$ & Nominal $a_1$ & Actual $a_0$ & Actual $a_1$\\\midrule
Homogeneous & 0.8 & 0.8 & 0.8 & 0.8\\
Heterogeneous & 0.25 & 1.5 & 0.25 & 1.5\\
Reversed quality & 0.25 & 1.5 & 1.5 & 0.25\\\bottomrule
\end{tabular}
\end{table}
A batch contains $N=10,000$ cases, with exactly $\lfloor fN\rfloor$ optional observations acquired at budget $f\in\{0,0.1,0.25,0.5,0.75,1\}$. Costs are equal for each optional observation and abstract; they are not measured tokens, FLOPs, money, or latency. The policy observes initial evidence and nominal group quality before ranking but cannot see the optional observation or class. This is a batch allocation problem rather than a fully sequential online stopping problem.

\subsection{Entropy and conditional information value}
Predictive entropy is $H(p)=-p\log p-(1-p)\log(1-p)$. The conditional error without acquisition is $e_0(L)=\min(p,1-p)$. Given $Y=+1$, $L_1$ is Gaussian with mean $2a^2$ and standard deviation $2a$; given $Y=-1$ its mean is $-2a^2$ with the same standard deviation. With $\Phi$ denoting the standard normal cumulative distribution function, the expected conditional error after acquisition is
\begin{equation}
 e_1(L,a)=p\Phi\left(\frac{-L-2a^2}{2a}\right)+(1-p)\Phi\left(\frac{L-2a^2}{2a}\right).
\end{equation}
Define the conditional value $\Delta(L,a)=e_0(L)-e_1(L,a)$. It is nonnegative because the Bayes decision can always ignore the new evidence. With independent cases, equal acquisition costs, and a fixed number of acquisitions, maximizing $\sum_i m_i\Delta(L_i,a_i)$ over binary masks $m_i$ with fixed sum is solved by selecting the largest values. An exchange argument proves optimality: replacing any selected case with an unselected case of higher value cannot increase conditional expected risk. This statement concerns expected risk, not the ordering of realized finite-sample errors.

For fixed $a$, value and entropy both rank cases by increasing closeness of $p$ to $1/2$. To see this, suppose $p\ge1/2$ and the current decision is positive. Let $A$ be a measurable region of optional observations on which a new decision switches to negative. With $P_-$ and $P_+$ the distributions of $X_1$ under the two classes, the expected improvement from this region is $(1-p)P_-(A)-pP_+(A)$. The optimal improvement is the supremum over all such regions (including the empty set). Each expression is nonincreasing in $p$, and symmetry covers $p\le1/2$. For the nondegenerate Gaussian observation, the Bayes switching region has positive probability for any finite $L$, giving strict decrease away from $1/2$. Hence entropy and value produce the same ordering for homogeneous quality, but not necessarily for heterogeneous quality.

\subsection{Policies and statistical evaluation}
The four policies are Random (rank independent uniform scores), Entropy (rank $H(p)$), Nominal value (rank $\Delta$ using nominal group quality), and Oracle value (rank $\Delta$ using actual group quality). The oracle is a model-based reference, not a policy that observes the unacquired outcomes. All policies share observations, class labels, groups, and random seeds within a scenario. Across scenarios the same class, group, and noise draws are reused, modifying only evidence strength. The study uses seeds 3100--3119, corresponding to 200,000 independent base instances with repeated scenario and policy evaluations. No data are used to fit a classifier or choose a threshold.

We report observed classification error, conditional expected error averaged over initial evidence and selection, and the group-specific acquisition rate. A seed is the unit of Monte Carlo replication. The descriptive primary contrast is the observed error of nominal value minus entropy at a 25\% budget under heterogeneous quality. Paired 95\% intervals use the Student-$t$ half-width $t_{0.975,19}s_d/\sqrt{20}$. The same contrasts are reported for reversed and homogeneous quality as stress controls. Intervals are unadjusted and describe synthetic-run variability; this study is not preregistered. The script uses fixed seeds and exports machine-readable results for all conditions and budgets.

\section{Results}
\subsection{Equal-budget policy comparison}
\begin{table}[h]
\centering\small
\caption{Observed classification error in percent, mean (95\% Monte Carlo half-width) at 25\% acquisition. Lower is better.}
\begin{tabular}{lrrr}\toprule
Policy & Homogeneous & Heterogeneous & Reversed quality\\\midrule
Random & 16.72 (0.21) & 16.57 (0.22) & 16.57 (0.21)\\
Entropy & 13.52 (0.17) & 13.85 (0.19) & 13.85 (0.19)\\
Nominal value & 13.52 (0.17) & 12.27 (0.16) & 18.04 (0.22)\\
Oracle value & 13.52 (0.17) & 12.27 (0.16) & 12.21 (0.17)\\\bottomrule
\end{tabular}
\end{table}

Table 2 shows that entropy and value ranking produce identical observed errors for homogeneous quality. For heterogeneous quality, nominal value and the oracle coincide because nominal and actual quality are equal. Their mean advantage over entropy is 1.572 percentage points (paired difference $-1.572$, 95\% interval $[-1.653,-1.491]$ points). After quality reversal, nominal value is 4.199 points worse than entropy (95\% interval $[4.107,4.290]$). It is even worse than random allocation in this particular setting. The expected errors show the same ordering: 12.20\% for nominal value and 13.86\% for entropy under heterogeneous quality; 17.98\% for nominal value and 13.81\% for entropy under reversal. The result thus does not depend only on noise in the realized final decision.

\begin{figure}[h]
\centering\includegraphics[width=\textwidth]{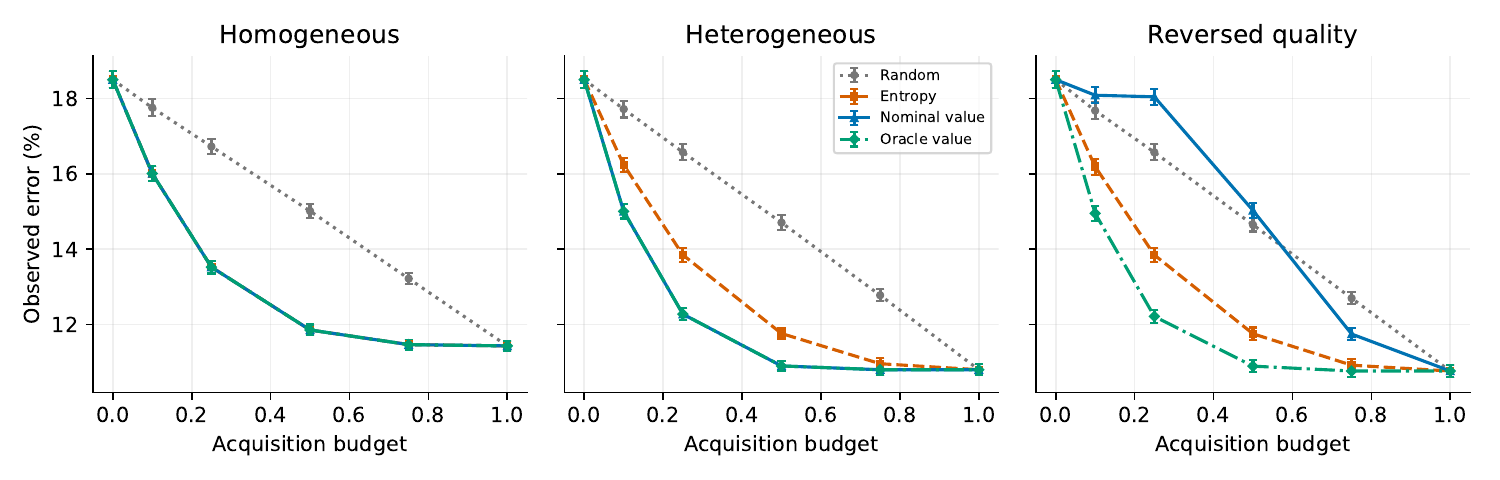}
\caption{Observed classification error over six fixed acquisition budgets. Bars denote 95\% Monte Carlo intervals. The nominal and oracle curves coincide in homogeneous and heterogeneous settings; in the homogeneous case entropy also coincides with them.}
\end{figure}

At zero budget all policies give error 18.50\%; at full budget all policies within a scenario are identical by design. Full-budget error is 11.43\% for homogeneous quality, 10.80\% for heterogeneous quality, and 10.76\% for reversed quality. Intermediate budgets reveal the allocation effect (Figure 1), which is absent when every instance or no instance receives the optional observation.

\subsection{Allocation mechanism}
\begin{figure}[h]
\centering\includegraphics[width=\textwidth]{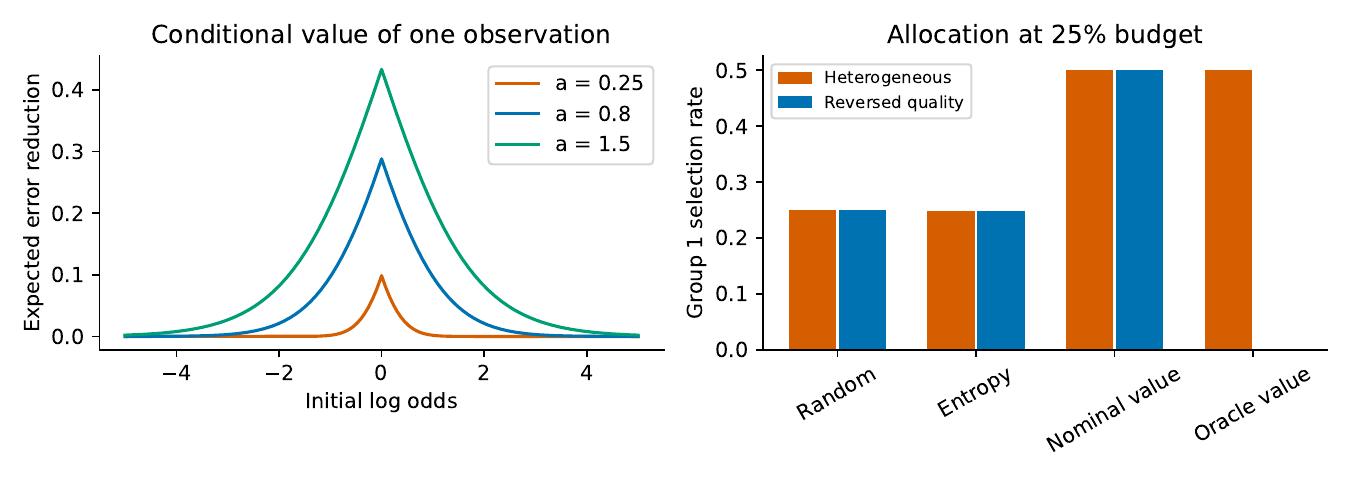}
\caption{Left: analytic expected error reduction as a function of initial log odds for three optional-evidence strengths. Right: proportion of group 1 cases acquired under a 25\% total budget. Group 1 has high nominal quality in both displayed scenarios but low actual quality after reversal.}
\end{figure}

At 25\% total budget under heterogeneous quality, entropy selects 24.89\% of group 1, while nominal value selects 50.06\%. Because group 1 represents approximately half of the batch, the latter allocates almost the entire budget to the high-quality group. Under quality reversal, the nominal ranking is unchanged, but the oracle selects approximately 0.001\% of group 1, now the weak-evidence group. Entropy does not use the group marker and is insensitive to the reversal in its selection. This example makes the failure mechanism explicit: the nominal policy prioritizes observations believed to be informative even when their true decision value is low.

\section{Discussion}
The conditional value formula explains why a high-entropy case is not necessarily the best target for extra computation. When all possible observations are equally informative, uncertainty is sufficient for ranking. When evidence quality differs, an uncertainty-only rule discards relevant information about the next operation. In the matched Gaussian setting, value ranking minimizes conditional expected zero-one loss at the given batch budget. Its advantage is therefore a consequence of the decision model, not a new optimizer.

The reversal experiment establishes a separate limitation. The value-aware allocator depends on a reliable model of the quality of future evidence. The oracle is deliberately included to distinguish achievable performance with known quality from failure due to the nominal ranking. Entropy is comparatively robust to this particular shift because its score omits the quality variable, not because uncertainty is generally robust to distribution shift. If the initial posterior is miscalibrated or the final decoder is also misspecified, the comparison can differ. Those interventions are outside the current design.

The medical reasoning motivation suggests a testable direction for subsequent work: evaluate whether uncertainty predicts improvement from a larger inference budget, rather than only whether it predicts error under the current budget. Such a test would require real model rollouts, held-out tasks, token or latency measurements, calibrated estimates of incremental benefit, and comparisons at matched cost. The present numerical result does not measure any of these quantities.

\subsection{Limitations}
The class prior, likelihood family, and evidence independence assumptions are fixed. The optional evidence is represented by one scalar observation of equal cost, not a chain of reasoning tokens. The oracle and final decoder know actual likelihood parameters; this is privileged simulation information. Group is an artificial binary variable, not a patient demographic or a protected attribute. Batch-wide selection requires access to the initial evidence for all instances and does not address streaming arrival or multi-step decisions. The extreme quality reversal is an illustrative stress case rather than an empirically estimated deployment shift. No real medical decision, language model, or patient data are included. Clinical conclusions and claims about deployment efficiency are unwarranted.

\section{Conclusion}
In a two-stage Gaussian decision problem, entropy ranking is adequate when the value of optional evidence depends only on current uncertainty. Heterogeneous evidence quality changes this ordering, enabling a correctly specified value-aware allocation to improve decisions at equal acquisition cost. A misspecified quality model reverses the advantage. The benchmark motivates evaluating both uncertainty and the reliability of predicted incremental benefit when designing adaptive inference policies.

\section*{Declarations}

\textbf{Ethics approval and consent to participate.}
Not applicable. This study uses exclusively synthetic data
and does not involve human or animal participants, patient
records, clinical images, or medical datasets.

\textbf{Consent for publication.}
Not applicable.

\textbf{Data and code availability.}
The reproducibility archive contains the synthetic data
generator, evidence allocation algorithms, simulation code,
numerical results, statistical summaries, and figure generation
scripts. All synthetic data can be regenerated using the
specified simulation parameters and random seeds. No external
datasets are required to reproduce the experiments.

\textbf{Competing interests.}
The authors declare that they have no competing interests.

\textbf{Funding.}
This research received no external funding.

\textbf{Authors' contributions.}
David Yang contributed to the conceptualization and methodology.
Lucas Tierney contributed to the mathematical formulation
and theoretical analysis. Nathan Madden conducted the
computational experiments and analyzed the results.
Peng Yun contributed to synthetic data generation and
experimental validation. James Wilson contributed to the
interpretation of results and manuscript revision.
All authors reviewed and approved the final manuscript.

\appendix
\section{Further properties of conditional decision value}
\subsection{Perfect and uninformative measurements}
Fix the initial log odds $L$. As the optional strength $a$ tends to zero, the optional log likelihood $L_1=2a(aY+\epsilon_1)$ tends to zero in probability. The conditional Bayes error tends to $e_0(L)$ and the value tends to zero. As $a$ tends to infinity, the class-conditional means of $L_1$ dominate its standard deviation; the conditional error tends to zero and the value tends to $e_0(L)$. Hence
\begin{equation}
0\leq \Delta(L,a)\leq \min(p,1-p).
\end{equation}
At $L=0$, the error after acquisition is $\Phi(-a)$, and the value simplifies to $1/2-\Phi(-a)$. For $a=0.25,0.8,1.5$, this yields approximately 0.0987, 0.2881, and 0.4332. A case can therefore have maximal initial entropy but little expected improvement if the next observation is weak. An uncertainty score cannot distinguish these three cases by itself.

For $a_h>a_l>0$, a weaker observation can be generated from a stronger observation by $X_l=(a_l/a_h)X_h+\sqrt{1-(a_l/a_h)^2}\,\epsilon$, where $\epsilon$ is independent standard normal noise. Conditional on $Y$, this has mean $a_lY$ and variance one. The weaker observation is a randomized transformation of the stronger observation, so a decision maker with access to the stronger experiment can reproduce any decision rule that uses the weaker one. The conditional Bayes risk cannot increase with strength, a special case of the comparison of experiments \cite{blackwell}. This yields monotonicity in quality independent of monotonicity in initial uncertainty.

\subsection{Risk regret and acquisition cost}
Let $m^*$ denote a value-optimal mask and $\tilde m$ a mask selected from a nominal quality model. Their conditional risk difference is
\begin{equation}
R(\tilde m)-R(m^*)=\frac1N\sum_i(m_i^*-\tilde m_i)\Delta_i\geq0,
\end{equation}
where $\Delta_i$ uses actual quality. If every nominal score differs from actual value by at most $\varepsilon$ and both masks acquire $k$ cases, then the regret is at most $2k\varepsilon/N$. Indeed, the sum of nominal values under $m^*$ cannot exceed the sum under $\tilde m$, and each of the two differences between actual and nominal sums is bounded by $k\varepsilon$. The upper bound is conditional on a uniform score-error bound and does not require independence of the ranking errors. In the reversal experiment no small uniform bound is assumed, so the large regret is consistent with this result.

If instead the decision maker pays a constant price $\lambda$ per acquisition and has no hard budget, the conditional objective separates across cases, yielding the rule $m_i=\mathbf{1}\{\Delta_i>\lambda\}$ (ties arbitrary). With nonuniform costs and a hard total budget, the problem becomes a binary knapsack allocation; sorting by value alone is not in general optimal. These extensions are analytical consequences of the model, not evaluated policies. A practical adaptive inference system would need validated estimates of both incremental utility and computational cost.
\section{Additional numerical summaries}
The following tables are derived from the archived CSV outputs of the original 20-seed simulation. No additional cases are generated. They report intermediate-budget error contrasts and the expected-risk comparison, complementing the observed errors in the main text. The nominal-versus-entropy contrast is paired by seed, and the expected-risk columns use the known simulation likelihood. These quantities isolate policy effects from stochastic realization of the second observation, but are not estimates of clinical error.

\begin{table}[htbp]
\centering\small
\caption{Nominal value minus entropy observed error in percentage points, paired 95\% Monte Carlo intervals.}
\begin{tabular}{rlrr}\toprule
Budget & Scenario & Difference & 95\% interval\\\midrule
0.10 & Homogeneous & 0.000 & [0.000, 0.000]\\
0.10 & Heterogeneous & -1.236 & [-1.300, -1.171]\\
0.10 & Reversed quality & 1.894 & [1.843, 1.945]\\
0.25 & Homogeneous & 0.000 & [0.000, 0.000]\\
0.25 & Heterogeneous & -1.572 & [-1.653, -1.491]\\
0.25 & Reversed quality & 4.199 & [4.107, 4.290]\\
0.50 & Homogeneous & 0.000 & [0.000, 0.000]\\
0.50 & Heterogeneous & -0.861 & [-0.907, -0.815]\\
0.50 & Reversed quality & 3.273 & [3.194, 3.353]\\
0.75 & Homogeneous & 0.000 & [0.000, 0.000]\\
0.75 & Heterogeneous & -0.159 & [-0.185, -0.134]\\
0.75 & Reversed quality & 0.827 & [0.782, 0.871]\\
\bottomrule
\end{tabular}
\end{table}

\begin{table}[htbp]
\centering\small
\caption{Conditional expected and realized classification error (percent) at 25\% budget.}
\begin{tabular}{llrr}\toprule
Scenario & Policy & Expected & Observed\\\midrule
Homogeneous & Random & 16.675 & 16.724\\
Homogeneous & Entropy & 13.546 & 13.522\\
Homogeneous & Nominal value & 13.546 & 13.522\\
Homogeneous & Oracle value & 13.546 & 13.522\\
Heterogeneous & Random & 16.526 & 16.573\\
Heterogeneous & Entropy & 13.857 & 13.847\\
Heterogeneous & Nominal value & 12.196 & 12.274\\
Heterogeneous & Oracle value & 12.196 & 12.274\\
Reversed quality & Random & 16.495 & 16.569\\
Reversed quality & Entropy & 13.812 & 13.845\\
Reversed quality & Nominal value & 17.982 & 18.043\\
Reversed quality & Oracle value & 12.170 & 12.213\\
\bottomrule
\end{tabular}
\end{table}

\end{document}